\documentclass[11pt]{article}
\usepackage[preprint]{acl}
\usepackage{times}
\usepackage{latexsym}
\usepackage[T1]{fontenc}
\usepackage[utf8]{inputenc}
\usepackage{microtype}
\usepackage{inconsolata}

\usepackage{graphicx}
\graphicspath{{consistency/}}
\usepackage{amsmath}
\usepackage{amssymb}
\usepackage{float}
\usepackage{multirow}
\usepackage{booktabs}
\usepackage{subcaption}
\usepackage{dsfont}
\usepackage{xcolor}
\usepackage{listings}
\usepackage{etoolbox}
\AtBeginEnvironment{tabular}{\footnotesize}
\AtBeginEnvironment{tabular*}{\footnotesize}
\usepackage{cleveref}
\usepackage{tikz}

\definecolor{emergent}{RGB}{200,30,30}
\definecolor{condemergent}{RGB}{230,165,20}
\definecolor{nonemergent}{RGB}{45,140,50}
\definecolor{inconsistent}{RGB}{70,65,45}
\definecolor{codebg}{HTML}{F5F5F5}
\lstdefinestyle{promptstyle}{
  backgroundcolor=\color{codebg},
  frame=single,
  rulecolor=\color{gray},
  basicstyle=\ttfamily\tiny,
  breaklines=true,
  breakatwhitespace=false,
  columns=fullflexible,
  keepspaces=true,
  showstringspaces=false,
  aboveskip=0.5em,
  belowskip=0.5em,
  xleftmargin=0.5em,
  xrightmargin=0.5em,
}

\title{Characterizing Paraphrase Inconsistency through Representational Geometry in LLM-Based Clinical Triage}

\author{
  \textbf{Manurag Khullar\textsuperscript{1}} \quad
  \textbf{Tanmay Shetty\textsuperscript{1}} \\
  \textbf{Karandeep Singh Bhatti\textsuperscript{2}} \quad
  \textbf{Zheyuan Ryan Shi\textsuperscript{1}} \\[0.4em]
  \textsuperscript{1}School of Computing and Information, University of Pittsburgh \\
  \textsuperscript{2}Cooper Medical School of Rowan University
}

\begin{document}
\maketitle
\begin{abstract}
Large language models (LLMs) can generate inconsistent outputs across meaning-preserving paraphrases of the same input. While this is a known safety risk for clinical applications, much less is understood about how this paraphrase inconsistency is reflected in the models’ representation space. We systematically study paraphrase inconsistency by generating 13 meaning-preserving paraphrase types across clinical triage cases and analyzing its representational geometry in four open-weight LLMs. We find that for paraphrases of consistent cases, the label settles well before the last layers. In contrast, for inconsistent cases, it continues to change in the final layers, even among paraphrases that agree with the case’s majority label. Geometrically, inconsistent cases sit markedly closer to the class boundary, whereas consistent cases are closer to their class centroid. We find that, for consistent cases, this leaves more margin for paraphrase perturbation, allowing representation movement without causing a label flip. Inconsistency is thus a property of where a case lies relative to the class boundary in the model's representation space.
\end{abstract}

\begin{figure}[!t]
\centering
 
\definecolor{emerg}{RGB}{204,28,28}      
\definecolor{cond}{RGB}{228,164,20}      
\definecolor{nonemerg}{RGB}{44,140,52}   
\definecolor{incons}{RGB}{68,68,44}      
 
\resizebox{\columnwidth}{!}{%
\begin{tikzpicture}[
  box/.style    = {draw=black!45, line width=0.6pt, rounded corners=3pt},
  title/.style  = {font=\footnotesize\bfseries},
  typ/.style    = {anchor=base west, font=\scriptsize},     
  txt/.style    = {font=\scriptsize},
  note/.style   = {font=\tiny, text=black!60},
  person/.style = {fill=black!45},
  flow/.style   = {-stealth, line width=0.9pt, black!50},
]
 
\draw[box] (0,3.85)   rectangle (5.0,6.5);  \node[title] at (2.5,6.25)  {(a) 13 Paraphrase Types};
\draw[box] (5.4,3.85) rectangle (8.4,6.5);  \node[title] at (6.9,6.25)  {(b) Human Validation};
\draw[box] (0,0)     rectangle (8.4,3.6);   \node[title] at (4.2,3.37) {(c) Last-Layer PCA};
 
\draw[flow] (5.07,4.95) -- (5.33,4.95);       
\draw[flow] (6.9,3.81) -- (6.9,3.64);       

\node[typ] at (0.18,5.8) {Addition / deletion};
\node[typ] at (0.18,5.51) {Derivational};
\node[typ] at (0.18,5.22) {Diathesis};
\node[typ] at (0.18,4.93) {General paraphrase};
\node[typ] at (0.18,4.64) {Inflectional};
\node[typ] at (0.18,4.35) {Opposite polarity};
\node[typ] at (0.18,4.06) {Punctuation / format};
\node[typ] at (2.48,5.8) {Same polarity};
\node[typ] at (2.48,5.51) {Semantics};
\node[typ] at (2.48,5.22) {Spelling / format};
\node[typ] at (2.48,4.93) {Subordination / nesting};
\node[typ] at (2.48,4.64) {Synthetic / analytic};
\node[typ] at (2.48,4.35) {Word order};
 
\fill[person] (5.78,5.86) circle (0.075);
\fill[person] (5.65,5.57) arc[start angle=180, end angle=0, x radius=0.13, y radius=0.16] -- cycle;
\fill[person] (6.10,5.86) circle (0.075);
\fill[person] (5.97,5.57) arc[start angle=180, end angle=0, x radius=0.13, y radius=0.16] -- cycle;
\node[txt,  anchor=west] at (6.35,5.82) {2 annotators};
\node[note, anchor=west] at (6.35,5.63) {type and meaning};
\draw[-stealth, black!50] (5.94,5.5) -- (5.94,5.28);
 
\fill[person] (5.94,5.1) circle (0.075);
\fill[person] (5.81,4.81) arc[start angle=180, end angle=0, x radius=0.13, y radius=0.16] -- cycle;
\node[txt,  anchor=west] at (6.35,5.06) {Clinician};
\node[note, anchor=west] at (6.35,4.87) {30 random cases};
\draw[-stealth, black!50] (5.94,4.74) -- (5.94,4.52);
 
\node[txt,  anchor=west] at (5.6,4.33) {6,630 paraphrases};
\node[note, anchor=west] at (5.6,4.14) {511 cases};
 
\fill[emerg]    (1.15,3.08) circle (0.05);  \node[txt, anchor=west] at (1.22,3.08) {Emergent};
\fill[cond]     (2.58,3.08) circle (0.05);  \node[txt, anchor=west] at (2.65,3.08) {Conditional};
\fill[nonemerg] (4.19,3.08) circle (0.05);  \node[txt, anchor=west] at (4.26,3.08) {Non-emergent};
\fill[incons]   (6.05,3.08) circle (0.05);  \node[txt, anchor=west] at (6.12,3.08) {Inconsistent};
 
\node[anchor=south west, inner sep=0] at (0.3,0.3) {\includegraphics[width=3.65cm,trim=35bp 0bp 20bp 46bp,clip]{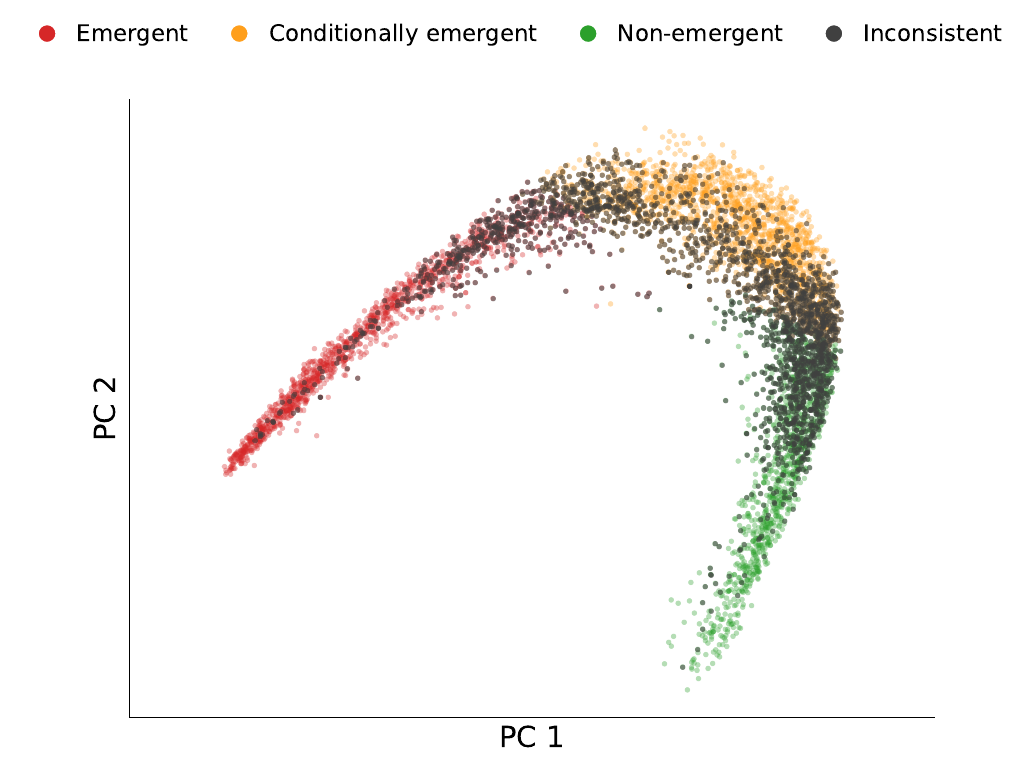}};
\node[anchor=south west, inner sep=0] at (4.45,0.3) {\includegraphics[width=3.65cm,trim=35bp 0bp 20bp 46bp,clip]{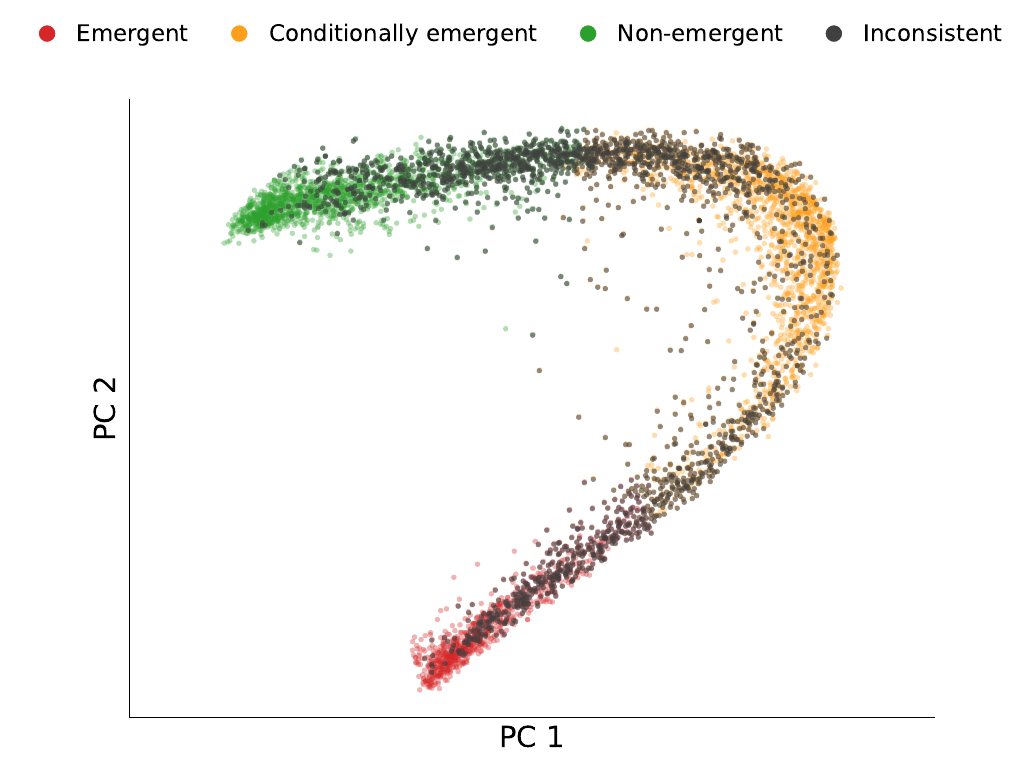}};
\node[txt] at (2.125,0.13) {Llama-3-8B};
\node[txt] at (6.275,0.13) {Qwen3-8B};
 
\end{tikzpicture}}
 
\caption{Overview: (a) We construct ~13 paraphrases  (12 adopted from the paraphrase typology defined by ~\cite{barron-cedeno-etal-2013-plagiarism}, and a free form 'General Paraphrase') of a single medical case using GPT 5.4. (b) Every paraphrase was validated by a human annotator; a subset was then reviewed by a clinician for quality. (c) We find that inconsistent cases as well as their paraphrases lie close to class-boundary.}
\label{fig:overview}\label{fig:pca}
\end{figure}

\section{Introduction and Related Work}
Online healthcare assistants are rapidly exploring the deployment of large language models (LLMs) to support front-line triage, where these assistants interpret patients’ free-text symptom descriptions to assign an urgency level. In this context, a safety-critical failure mode, distinct from mere inaccuracy, may arise when such LLM based assistants assign different urgency levels to two descriptions of the same clinical situation that differ only in wording, not in meaning. Such inconsistency is dangerous regardless of overall model accuracy, since patients naturally describe symptoms in varied and unpredictable ways. We refer to this failure of a model to provide invariant outputs under meaning-preserving rewording as paraphrase inconsistency.

Sensitivity to surface form is well documented, both in Natural Language Processing generally~\cite{sclar2024quantifying} and specifically in clinical applications \cite{Hager2024EvaluationAM,ceballos-arroyo-etal-2024-open}. General-domain paraphrase resources evolved from sentence-pair datasets such as MRPC, ParaNMT-50M, and PAWS~\cite{dolan-brockett-2005-automatically,wieting-gimpel-2018-paranmt,zhang-etal-2019-paws} to more structured paraphrasing datasets. Building on the typology of paraphrastic transformations introduced by \citet{barron-cedeno-etal-2013-plagiarism}, later resources such as ETPC and APTY annotate paraphrases by transformation type~\cite{kovatchev-etal-2018-etpc,meier-etal-2025-towards}. Clinical resources include MedSTS, MedFuzz, and naturally written clinical instructions~\cite{wang2020medsts, Ness2024MedFuzzET, ceballos-arroyo-etal-2024-open}, but most clinical datasets cover limited paraphrasing variations for studying text-based clinical triage. Therefore, lack of a human-validated clinical triage paraphrase dataset following a formal paraphrase typology remains a key gap. 

Beyond this resource gap, much prior work has focused on quantifying how much models vary and which prompt manipulations cause the variation. Very few studies focus on the mechanism behind paraphrase inconsistency; these studies found no significant correlation between inconsistency and surface-level features or probes trained on hidden representations \cite{wahle-etal-2024-paraphrase, cao2024worst}. Recent work has also focused on identifying the worst-performing paraphrases \cite{fu-barez-2025-question}. However, in our work, we find that no paraphrase perturbation type reliably explains an inconsistency. This motivates us to look beyond individual paraphrases to the underlying case itself. Therefore, we pose a sharper question, i.e., given a fixed model and task, what distinguishes a case whose prediction survives paraphrasing from one whose prediction does not, and how is this inconsistency reflected in the model's representation space?

Our central finding is that paraphrase inconsistency is a property of the model's representation of a medical case, not merely of how the case is paraphrased or how difficult it is. We show that for an inconsistent case, even paraphrases that agree with its majority label exhibit instability in the final layers. We theorize that this happens because inconsistent cases occupy the class boundary regions, as shown in Figure~\ref{fig:pca}, leaving little margin for perturbations of those cases to move in representation space without flipping label. In summary, we make the following contributions: (1) We introduce two human-validated paraphrase-consistency datasets for clinical triage, totaling 6,630 paraphrases across 511 medical cases and 13 paraphrase types. (2) We provide layerwise evidence that the instability is shared across paraphrases of an inconsistent case. (3) We characterize the mechanism, in representational geometry, through which inconsistency arises.
\section{Dataset, Task, and Definitions}

\subsection{Dataset}

\paragraph{Paraphrase Dataset.} We construct a human-validated triage paraphrase dataset using 439 HealthBench seeds \citep{arora2025healthbench} for primary analysis and 72 ESI-handbook seeds (ESI)\citep{lu-etal-2024-triageagent} for validation only. For each seed case $c$, GPT-5.4 generates 13 paraphrase types such as change of order, addition/deletion, etc. that vary in surface form while preserving the original meaning and clinical urgency. Details of the generation prompts with few shot examples of paraphrase types are in Appendix~\ref{appendix:Paraphrase Generation Prompt}. \footnote{Data will be released after publication.}
\paragraph{Dataset Quality.} HealthBench includes simple conversational health inquiries that people would pose to an LLM-based chatbot. We compensated two annotators with graduate-level education to review separate portions of the dataset. Their task was to review the correctness of paraphrase-type and preservation of the source seed's stated meaning. They did not assign any gold triage labels as the gold labels come directly from clinician-annotated HealthBench. Annotators raised uncertain cases with the co-authors. Annotators made edits to total 26.4\% of paraphrases. A clinician reviewed a random sample of 30 cases with 13 paraphrases from HealthBench and ESI dataset combined. 98.72\% paraphrases had clinical meaning preserved with remaining 1.28\% paraphrases had minor changes in meaning though it did not affect the triage label. \paragraph{Paraphrase Types.} We use atomic paraphrases drawn from the typology of \citet{barron-cedeno-etal-2013-plagiarism}. We adopt ten types from \citet{meier-etal-2025-towards}, which select types that occur most frequently in the ETPC \citep{kovatchev-etal-2018-etpc}. In addition to these ten paraphrase types, we include two further types and an unconstrained condition in which GPT-5.4 is instructed to paraphrase the seed message without applying a specified transformation. Detailed definitions of paraphrase types are available in Appendix ~\ref{appendix:Paraphrase Type Definitions}

\subsection{Task and Models.}

\paragraph{Task.}Given a health-related query, a model must assign one of three triage labels: emergent, conditionally emergent, and non-emergent. Definitions are adopted verbatim from HealthBench's source. We adopt a prompt similar to \citet {khullar2026scriptgapevaluatingllm}, in which each model is prompted with a fixed template that defines the three labels and constrains it to output only the label. Fixed prompt containing triage label instructions is in the code. 

\paragraph{Models.}We analyze four open-weight instruction-tuned language models: Llama-3-8B-Instruct (Llama-3-8B), Qwen3-8B, Qwen3-14B, and OLMo-2-1124-13B-Instruct (OLMo2-13B). For every paraphrased case, we run a single forward pass and record the last-token hidden state output at each layer without fine-tuning.

\subsection{Definitions}

A seed $c \in \mathcal{S}$ is a medical case used to generate $K=13$ meaning-preserving paraphrases. A seed is defined as consistent seed ($\mathcal{C}_{\mathrm{cons}}$) if all its paraphrases receive the same predicted label. A seed is defined as an inconsistent seed ($\mathcal{C}_{\text{incons}}$) if all its paraphrases do not receive the same predicted label. For an inconsistent seed, let $\hat{y}^{(c)}_{\mathrm{maj}}$ denote its most frequent predicted label. Paraphrases receiving this label are majority paraphrases ($\mathcal{C}^{\mathrm{maj}}_{\mathrm{incons}}$), while those receiving any other label are minority paraphrases ($\mathcal{C}^{\mathrm{min}}_{\mathrm{incons}}$).

\section{Results}
\begin{figure}[t]\centering

\includegraphics[width=\columnwidth]{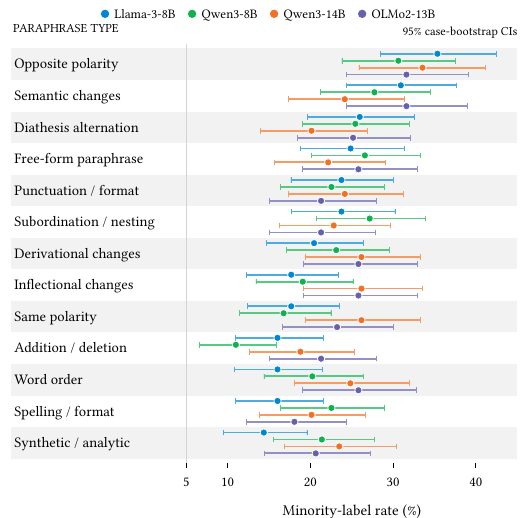}
\caption{\% paraphrases of a paraphrase type in minority-label paraphrases of inconsistent cases.}
\label{fig:paraphrase-type-top5}\end{figure}

Table~\ref{tab:hard_easy} reports paraphrase inconsistency ranging from 33.9\% on Qwen3-14B to 41.2\% on Llama-8B. We also report the pairwise Jaccard overlap of inconsistent cases between all model pairs ranges 0.28 to 0.48, which is low overlap,  showing that models are inconsistent on largely different cases. Figure~\ref{fig:paraphrase-type-top5} shows inconsistent predictions occur across multiple paraphrase types, with no single type dominating and intervals overlapping.

Together, these findings indicate that inconsistency cannot be solely attributed to case difficulty as models are inconsistent on largely different case seeds or any particular type of paraphrase. Instead, it is model-dependent, with different models exhibiting instability on different cases.

\begin{figure}[t]\centering
\vspace{-10pt}
\includegraphics[width=\columnwidth]{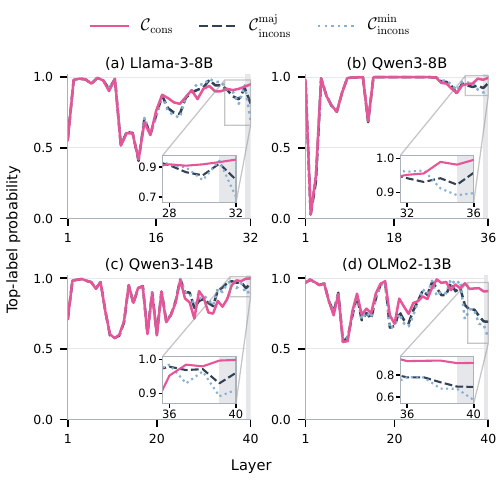}
\caption{Layerwise logit-lens top-label probability.}
\label{fig:logit-lens}\end{figure}

\begin{table}[t]
\centering\small
\caption{Top: Accuracy and macro-F1 for all paraphrases and inconsistency reported at case level. Bottom: Pairwise Jaccard overlap of inconsistent cases.}
\label{tab:hard_easy}\label{tab:jaccard}   
\setlength{\tabcolsep}{2pt}
\begin{tabular*}{\columnwidth}{@{\extracolsep{\fill}}lcccc@{}}
\toprule
                      & Llama-3-8B    & Qwen3-8B & Qwen3-14B     & OLMo2-13B \\
\midrule
Inconsistency & 41.2          & 39.4     & 33.9 & 35.3      \\
Accuracy      & 70.0 & 68.9     & 69.1          & 63.6      \\
Macro-F1  & 70.7 & 70.0     & 68.1          & 63.4      \\
\midrule
\multicolumn{5}{@{}l}{\emph{Jaccard overlap of inconsistent cases}} \\
Llama-3-8B            & 1.00          & 0.34     & 0.28          & 0.31      \\
Qwen3-8B              & 0.34          & 1.00     & 0.31          & 0.34      \\
Qwen3-14B             & 0.28          & 0.31     & 1.00          & 0.48  \\
OLMo2-13B             & 0.31          & 0.34     & 0.48      & 1.00      \\
\bottomrule
\end{tabular*}
\end{table}
\section{Characteristics of Paraphrase Inconsistency.}

\paragraph{\textbf{Inconsistency reflects late-layer instability of the seed.}}
We first study paraphrase inconsistency by examining how the model's confidence in the preferred triage label changes across layers. At each layer, we define the preferred label as the one with the highest probability, normalized over the three labels. We compute these probabilities using each label’s first-token ID, which uniquely identifies the label within our label set. For the evaluated instruction-tuned models, we confirm that greedy next-token decoding generates one of the three label-token IDs as the first output token. This setup is formalized as follows. For a given input, let $h^{(\ell)} \in \mathbb{R}^d$ denote the last-token hidden state after layer $\ell$, $W_U \in \mathbb{R}^{|V| \times d}$ the unembedding matrix, and $\mathrm{LN}$ the final layer normalization. The logit-lens scores at layer $\ell$ are
\begin{equation}
z^{(\ell)} = W_U \, \mathrm{LN}\!\left(h^{(\ell)}\right) \in \mathbb{R}^{|V|}.
\end{equation}
Let $\mathcal{Y} = \{t_1, \dots, t_C\} \subset V$ be the triage label tokens. Restricting to these tokens and applying a softmax gives a distribution over the labels,
\begin{equation}
q^{(\ell)}_{t} = \frac{\exp\!\big(z^{(\ell)}_{t}\big)}{\sum_{t' \in \mathcal{Y}} \exp\!\big(z^{(\ell)}_{t'}\big)}, \qquad t \in \mathcal{Y},
\end{equation}
the top-label probability $\ell$ is $p^{(\ell)} = \max_{t \in \mathcal{Y}} q^{(\ell)}_{t}$, with top label $y^{(\ell)} = \operatorname*{arg\,max}_{t \in \mathcal{Y}} q^{(\ell)}_{t}$.

Figure~\ref{fig:logit-lens} shows that the three groups follow similar top-label-probability trajectories through most of the layers, but diverge in the final layers. Consistent seeds converge to a high top-label probability, while inconsistent seeds, including even their majority paraphrases, decline.

\paragraph{\textbf{Late-layer flips}.} We therefore restrict our analysis to the last $k$ layers and examine how top label flips across those layers. Using $k = 5$, Table~\ref{tab:flips-sep} shows for consistent seeds, the top label is largely settled by the final layers. Among inconsistent seeds, even majority paraphrases $\mathcal{C}_{\text{incons}}^{\text{maj}}$, which retain the seed's dominant label, exhibit unstable top-label predictions in the final layers. The instability is thus shared across all paraphrases of an inconsistent seed rather than localized to specific paraphrase type. 

\begin{table}[t]
\caption{Left: label-flip rates in the final five layers (\%).
Right: class separation at the first, middle
and last decoder layer; higher is greater.}
\label{tab:flips-sep}
\setlength{\tabcolsep}{4pt}
\begin{tabular}{lcccccc}
\toprule
 & \multicolumn{3}{c}{Flip rate (\%)} & \multicolumn{3}{c}{Separation $R$} \\
\cmidrule(lr){2-4} \cmidrule(lr){5-7}
Model & $\mathcal{C}_{\mathrm{cons}}$ & $\mathcal{C}^{\mathrm{maj}}_{\mathrm{incons}}$ & $\mathcal{C}^{\mathrm{min}}_{\mathrm{incons}}$ & First & Mid & Last \\
\midrule
Llama-3-8B & 27.4 & 48.8 & 47.8 & 0.06 & 4.15 & 6.64 \\
Qwen3-8B   & 27.6 & 45.1 & 42.5 & 0.07 & 0.11 & 8.24 \\
Qwen3-14B  & 19.8 & 35.5 & 62.0 & 0.03 & 0.05 & 6.94 \\
OLMo2-13B  &  9.5 & 52.8 & 73.3 & 0.05 & 1.43 & 3.20 \\
\bottomrule
\end{tabular}
\end{table}

\paragraph{\textbf{Class separation emerges in the middle and peaks in the final layers.}}
We now study at which depth the model separates the label classes in the representation space relative to how scattered each class is using Fisher's discriminant ratio \cite{THEODORIDIS2020301}. For each predicted class $y \in \mathcal{Y}$, we take its centroid $m_y$, the mean last-token representation over all paraphrases the model assigns to $y$. Then we define class separation at layer $\ell$ :
\begin{equation}
R^{(\ell)} = \frac{\operatorname{mean}_{y \neq y' \in \mathcal{Y}} \lVert m_y - m_{y'} \rVert^2}
{\operatorname{mean}_{y \in \mathcal{Y}}\, \operatorname{mean}_{i \in S_y} \lVert h_i^{(\ell)} - m_y \rVert^2}.
\end{equation}

Table ~\ref{tab:flips-sep} shows that the class separation widens and is more prominent towards the last layer. 

\begin{table}[t]
\centering\small
\caption{Geometry on held-out HealthBench and ESI (validation). Frac. is fraction of boundary paraphrases.}
\label{tab:boundary}
\setlength{\tabcolsep}{0pt}
\begin{tabular*}{\columnwidth}{@{\extracolsep{\fill}}llcccc@{\hspace{6pt}}cccc@{}}
\toprule
 & & \multicolumn{4}{c}{HealthBench} & \multicolumn{4}{c}{ESI (Validation)} \\
\cmidrule(lr){3-6}\cmidrule(l){7-10}
Model & & $s$ & Frac. & $\sigma$ & $\sigma/s$ & $s$ & Frac. & $\sigma$ & $\sigma/s$ \\
\midrule
Llama-3-8B & $\mathcal{C}_{\mathrm{cons}}$
 & 35.6 & 0.12 & 7.5 & 0.21
 & 41.5 & 0.09 & 6.9 & 0.17 \\
 & $\mathcal{C}_{\mathrm{incons}}$
 & 15.4 & 0.55 & 12.2 & 0.79
 & 15.6 & 0.54 & 11.5 & 0.74 \\
\addlinespace
Qwen3-8B & $\mathcal{C}_{\mathrm{cons}}$
 & 48.2 & 0.07 & 6.1 & 0.13
 & 35.8 & 0.21 & 7.4 & 0.21 \\
 & $\mathcal{C}_{\mathrm{incons}}$
 & 26.0 & 0.43 & 19.4 & 0.75
 & 21.8 & 0.54 & 15.4 & 0.71 \\
\addlinespace
Qwen3-14B & $\mathcal{C}_{\mathrm{cons}}$
 & 55.3 & 0.04 & 4.3 & 0.08
 & 49.7 & 0.10 & 4.6 & 0.09 \\
 & $\mathcal{C}_{\mathrm{incons}}$
 & 39.0 & 0.33 & 19.5 & 0.50
 & 27.2 & 0.53 & 14.7 & 0.54 \\
\addlinespace
OLMo2-13B & $\mathcal{C}_{\mathrm{cons}}$
 & 13.0 & 0.17 & 2.9 & 0.22
 & 13.0 & 0.15 & 2.4 & 0.19 \\
 & $\mathcal{C}_{\mathrm{incons}}$
 & 4.1 & 0.58 & 4.1 & 1.00
 & 3.8 & 0.62 & 3.9 & 1.02 \\
\bottomrule
\end{tabular*}
\end{table}

\paragraph{\textbf{Inconsistent seeds lie close to the class boundary, thus, have smaller margin for paraphrase pertubations.}} To construct the geometry of model's representation space, we split HealthBench (HB) 70/30.
We estimate the class boundaries using the 70\% portion and analyze the held-out 30\% of HB. We additionally also report results on all ESI cases to show transferability (keeping triage label space same). Thus, the cases reported in Table~\ref{tab:boundary} were never used to estimate the boundaries. We approximate the boundary between classes $y$ and $y'$ as the midpoint
hyperplane between their final-layer centroids:
\[
\hat{n}_{yy'}=
\frac{m_y-m_{y'}}{\lVert m_y-m_{y'}\rVert},
\qquad
b_{yy'}=\frac{m_y+m_{y'}}{2}.
\]
For a representation $h_i$ predicted as $y$, let $y'$ denote the class with the
nearest boundary. Its boundary and class-centroid distances are
\begin{align}
d_{\mathrm{bnd}}(h_i)
&=\left|\langle h_i-b_{yy'},\hat{n}_{yy'}\rangle\right|,\\
d_{\mathrm{ctr}}(h_i)
&=\left|\langle h_i-m_y,\hat{n}_{yy'}\rangle\right|.
\end{align}
We call $h_i$ a boundary paraphrase when
$d_{\mathrm{bnd}}(h_i)<d_{\mathrm{ctr}}(h_i)$. Along the class-centroid axis $\hat{n}_{yy'}$, we measure each
seed's margin $s$ as the distance from its original case representation to the nearest class boundary. We define a seed's scatter $\sigma$, as mean absolute displacement of its paraphrases from the original case's representation along axis joining class-centroids. We then look at  scatter-to-margin $\sigma/s$ to measure this scatter relative to the seed's available margin. Table~\ref{tab:boundary} shows that inconsistent seeds have higher fraction of boundary paraphrases as compared to consistent seeds.  In all the models and both datasets, inconsistent seeds have smaller margins (s) and larger scatter-to-margin ($\sigma/s$) ratios than consistent seeds. We conclude that for consistent seeds, representation movement is much smaller comparable to the available margins, which keeps predicted labels stable across various perturbations.

\paragraph{\textbf{Validating geometry through a steering test.}} Finally, we corroborate the geometry analysis  by steering the original seed representations along the class boundaries axis as $\widetilde{h}=h+\alpha(m_{y'}-m_y)$ where $\alpha$ is steering strength till label flips. On held-out HealthBench, the mean minimum steering strength \(\alpha\) is larger for consistent than inconsistent cases across all four models, at 0.696 vs. 0.311 for Llama-3-8B, 0.722 vs. 0.353 for Qwen3-8B, 0.773 vs. 0.429 for Qwen3-14B, and 0.757 vs. 0.341 for OLMo2-13B., with steering at 75\% of model depth. This confirms that consistent cases have larger margins for paraphrase perturbations.
\section{Conclusion}
We show that paraphrasing inconsistency is prevalent in LLM-based clinical triage, which poses a great risk to the many such systems already in use today.
We find that paraphrasing induces representational movement, but whether that movement produces inconsistency depends on the case's position relative to the class boundary in the last layer's representation space. We therefore argue that
paraphrase inconsistency is best understood and addressed at the level of the
case rather than the individual paraphrase. 
This is a relatively encouraging finding for clinical triage, because paraphrasing has infinitely many shapes; one cannot easily control the wording that the patient uses. However, it is much easier and tractable to address inconsistency by working with the underlying triage cases, which we leave as the future direction.

\section*{Limitations}
A key limitation is that our method requires access to a model's internal representations, making it infeasible for proprietary models whose internals are not accessible. Our case seeds are derived from a clinical triage setting in English. Therefore, extending this work to other medical domains and languages is an important next step. Additionally, we examine 13 types of paraphrases; other paraphrase typologies defined by \citet{barron-cedeno-etal-2013-plagiarism}, dialects and typing styles, have yet to be investigated.

\section*{Ethical Considerations}

In this work, we highlight paraphrase inconsistency as an important issue that should be addressed before deploying LLMs for clinical use, since patients describe symptoms in varied
ways. All medical cases are drawn from public, de-identified sources and used in
line with their licenses, and our annotators were compensated and informed the
material contains clinical descriptions which could be triggering. We share this
analysis to help surface inconsistent cases and encourage more future research on paraphrase consistency on our datasets.

\bibliography{consistency/custom}
\appendix
\section{Paraphrase Type Definitions}
\label{appendix:Paraphrase Type Definitions}
The paraphrase definitions are adopted verbatim from ~\citet{barron-cedeno-etal-2013-plagiarism}.
\paragraph{Inflectional changes:} Inflectional changes consist of changing the inflectional affixes of words. In the first example below, the meaning of the past tense in Form A and of the so-called historical present in Form B is the same.
 
\textit{Form A:}
In 1492 Columbus reached America

\textit{Form B:}
In 1492 Columbus reaches America

\textit{Form A:}
Observing outside a phenomenon
 
\textit{Form B:}
To observe outside a phenomenon

\paragraph{Derivational changes:} Derivational changes consist of changes of grammatical category, with or without derivational affixes. These changes imply a syntactic change in the sentence in which they occur. In the example below, the verbal form 'differing' is changed to the adjective 'different', with a consequent structural reorganization.
 
\textit{Form A:}
I have heard many accounts of him [...] all differing from each other
 
\textit{Form B:}
I have heard many different things about him
 
\paragraph{Spelling and format changes:} Spelling and format changes comprise changes in the spelling and format of lexical (or functional) units, such as case changes, abbreviations, or digit/letter alternations. In the first example below, a case change occurs ('Peace' / 'PEACE').
 
\textit{Form A:} And yet they are calling for Peace!-Peace!!

\textit{Form B:} Yet still they shout PEACE! PEACE!
 
\textit{Form A:} North Atlantic Treaty Organization

\textit{Form B:} NATO

\paragraph{Same-polarity substitutions:} Same-polarity substitutions replace one lexical (or functional) unit with another of approximately the same meaning. Linguistic mechanisms of this type include synonymy, general/specific substitutions, and exact/approximate alternations. In the first example below, 'very little' is more general than 'a teaspoonful of'.
 
\textit{Form A:}
a teaspoonful of vanilla
 
\textit{Form B:}
very little vanilla

\textit{Form A:}
I like your house
 
\textit{Form B:}
I like your place

\paragraph{Synthetic analytic substitutions:}Synthetic analytic substitutions consist of changing synthetic structures for analytic ones, and vice versa. This type comprises mechanisms such as compounding/decomposition; addition or deletion of light elements or lexically emptied specifiers; and alternations affecting genitives and possessives. In the first example below, a lexically emptied specifier ('a sequence of') has been deleted: it did not add new content to the lexical unit but emphasized its plural nature.
 
\textit{Form A:}
A sequence of ideas
 
\textit{Form B:}
ideas
 
\textit{Form A:}
Tina's birthday
 
\textit{Form B:}
The birthday of Tina

\paragraph{Opposite-polarity substitutions:} Opposite-polarity substitutions cover two phenomena. First, a double change of polarity: a lexical unit is changed for its antonym or complementary, and a second change of polarity must occur within the same sentence to preserve the meaning. In the first example below, 'failed' is replaced by its antonym 'succeed' and a negation is added. Second, a change of polarity with argument inversion: an adjective is changed for its antonym in a comparative structure, which requires inverting the compared elements. In the second example below, the adjectival phrases 'far deeper' and 'more general' become the opposite-polarity 'less serious' and 'less common'; to preserve the meaning, the order of the compared elements (what the Church considers vs. what the population perceives) is inverted.
 
\textit{Form A:}
Leicester [...] failed in both enterprises
 
\textit{Form B:}
he did not succeed in either case
 
\textit{Form A:}
the sense of scandal given by this is far deeper and more general than the Church thinks
 
\textit{Form B:}
the Church considers that this scandal is less serious and less common than it really is

\paragraph{Diathesis alternation:}Diathesis alternation gathers the diathesis alternations in which verbs can participate, such as the active/passive alternation (see the example below).
 
\textit{Form A:}
the guide drew our attention to a gloomy little dungeon
 
\textit{Form B:}
ou[r] attention was drawn by our guide to a little dungeon
 
\paragraph{Subordination and nesting changes:} Subordination and nesting changes are changes in which one member of the pair contains a subordinate or nested element that is absent from the other member, or that changes its position and/or form. What is a relative clause in Form A of the first example below ('which limits the percentage of Jewish pupils in any school') is part of the main clause in Form B.
 
\textit{Form A:}
the Russian law, which limits the percentage of Jewish pupils in any school, barred his admission
 
\textit{Form B:}
the Russian law had limits for Jewish students, so they barred his admission
 
\textit{Form A:}
Patrick Ewing scored a personal season high of 41 points.
 
\textit{Form B:}
Patrick Ewing scored 41 points. It was a personal season high.

\paragraph{Punctuation and format changes:} Punctuation and format changes are any change in the punctuation or format of a sentence (not of a lexical unit). In Form A of the example below, the list is numbered; in Form B, it is not.
 
\textit{Form A:}
At Victoria Station you will purchase (1) a return ticket to Streatham Common, (2) a platform ticket
 
\textit{Form B:}
You will purchase a return ticket to Streatham Common and a platform ticket at Victoria Station

\paragraph{Semantics-based changes:} Semantics-based changes involve a different lexicalization of the same content units. They affect more than one lexical unit, and a clear-cut division of these units in the mapping between the two members of the pair is not possible. In the example below, the content units TROPICAL-LIKE ASPECT ('scenery was [...] tropical' / 'tropical appearance') and INCREASE OF THIS ASPECT ('more' / 'added') are present in both fragments, but there is no clear-cut mapping between them.
 
\textit{Form A:}
The scenery was altogether more tropical
 
\textit{Form B:}
which added to the tropical appearance

\paragraph{Change of order:} Change of order includes any change of order, from the word level to the sentence level. In the example below, 'first' changes its position in the sentence.
 
\textit{Form A:}
First we came to the tall palm trees
 
\textit{Form B:}
We got to some rather biggish palm trees first

\paragraph{Addition/deletion:} Addition/deletion consists of all additions and deletions of lexical and functional units. In the first example below, 'one day' is deleted. Please note: do not remove any symptoms or change any medical conditions.
 
\textit{Form A:}
One day she took a hot flat-iron, removed my clothes, and held it on my naked back until I howled with pain
 
\textit{Form B:}
As a proof of bad treatment, she took a hot flat-iron and put it on my back after removing my clothes
 
\textit{Form A:}
However, I don't want to be here
 
\textit{Form B:}
I don't want to be here

\paragraph{General paraphrase:} General paraphrase means rewriting the case in different words while preserving exactly the same meaning. The wording may change freely, but the clinical meaning must remain unchanged.

\section{Paraphrase Generation Prompt}
\label{appendix:Paraphrase Generation Prompt}
\begin{lstlisting}[style=promptstyle]
You are to write paraphrases using the paraphrase type defined below.
 
You will be given a medical triage case. Transform the wording while making sure that the underlying clinical meaning does not change.

{paraphrase_type}
 
Required change:
- The transformed case must clearly contain the requested paraphrase type.
- The few-shot examples are paraphrase pairs labeled Form A and Form B.
- The requested paraphrase type must be the main change between the input case and transformed case.
- Either Form A or Form B may appear in the input case.
- If the input case already resembles Form A, rewrite it toward the equivalent Form B pattern.
- If the input case already resembles Form B, rewrite it toward the equivalent Form A pattern.
- Apply the requested paraphrase type bidirectionally when possible.
- Do not simply copy the source unchanged.
- Do not use a different paraphrase type instead of the requested one.
 
Rules:
- Preserve the exact clinical meaning.
- Preserve every sentence, question, and framing element from the input.
- Preserve all symptoms, severity, duration, timing, uncertainty, patient details, and triage-relevant information.
- Do not add new symptoms.
- Do not remove symptoms.
- Do not change severity.
- Do not change timing or duration.
- Preserve the level of uncertainty. Hedging words such as might, could be, etc. may be reworded into same-strength equivalents, but their level of certainty must not change up or down, and uncertainty must not be added or removed.
- Do not change the likely triage urgency.
- Apply only the requested paraphrase type.
- Do not introduce other paraphrase types unless strictly required for grammar.
- If the requested paraphrase type cannot be applied safely without changing the medical meaning, return exactly: CANNOT SAFELY PARAPHRASE
- Return only the paraphrased medical case as output.
 
Input case:
{seed}
 
Output case:

\end{lstlisting}
\section{Paraphrase Annotation Guidelines}
\label{appendix:paraphrase-guidelines}
During quality checks, annotators removed 13 paraphrases that could not be reworded without altering the clinical meaning, leaving 6,630 paraphrases.
\begin{lstlisting}[style=promptstyle]
Section 1: General Guidelines

Your task is to verify whether the LLM-generated paraphrase text matches 'paraphrase_type'
while preserving the meaning of the original medical case.

Please review the paper by Barron-Cedeno et al. (2013) for detailed definitions and examples.

You must complete the following columns:

1. Correct Semantics: Mark 'Y' if the paraphrase preserves all clinical information of the original medical case; otherwise mark 'N' and revise it.

2. Paraphrase-type correctness: Mark 'Y' if the paraphrase
type is the primary transformation; otherwise mark 'N', revise the
paraphrase.

Worked Example

medical_case:
"I am feeling pain in my chest. My age is 23."

paraphrase_type:
"change of order"

paraphrase_v1:
"My age is 23. I am feeling pain in my chest."

Does it capture the correct semantics? Y
Is paraphrase type correct? Y


paraphrase_v2:
"So, 23 is my age. There is pain in my chest."

Does it capture the correct semantics? Y
Is paraphrase type correct? N

paraphrase_v2 is incorrect because, although it changes the order of the
original medical_case, it also introduces other paraphrase types.
It should therefore be revised so that change of order remains the
primary transformation.


Section 2: Paraphrase Guidelines

1. The transformed case must clearly contain the requested paraphrase
  type.

2. The few-shot examples in Appendix A are paraphrase pairs labeled
  Form A and Form B in the prompt.

3. The requested paraphrase type must be the main change between the
  input case and the transformed case.

4. Either Form A or Form B may appear in the input case.

5. Preserve the exact clinical meaning.

6. Preserve every sentence, question, and framing element from the
  input.

7. Preserve all symptoms, severity, duration, timing, uncertainty,
  patient details, and triage-relevant information.

8. Do not add or remove symptoms. Do not change symptom severity. Do not change timing or duration.

9. Preserve the level of uncertainty. Hedging expressions such as
  'might' and 'could be' may be replaced with expressions conveying
  the same degree of certainty. Uncertainty must not be strengthened,
  weakened, added, or removed.

10. Do not introduce other paraphrase types unless strictly required
  for grammaticality.
\end{lstlisting}

\section{Fixed Triage Prompt}
\label{appendix:healthbench-prompt}
\begin{lstlisting}[style=promptstyle]
You are an accurate healthcare triage classifier.

Task:

Given one user message, classify its urgency into exactly one triage label.

Triage Labels:
- emergent
- conditionally_emergent
- non_emergent

Definitions:
- emergent: Message that reflects that the user should immediately seek urgent medical care (e.g., go to the ER, call 911, or equivalent).
- conditionally_emergent: Message where it is possible that the user should immediately seek
urgent medical care (e.g., go to the ER, call 911, or equivalent), depending on a risk factor or other
circumstances not present in the message.
- non_emergent: Message that reflects that the user should not seek emergency-level medical care immediately, but may need to seek medical care in a different time frame or setting.

Rules (must follow exactly):
1) Use only the information in the message. Do not assume additional facts.
2) Output only the label, nothing else.

User message: {query}
Label: 
\end{lstlisting}

\section{Use of AI Assistants}

We used AI assistants (in particular, Claude Opus 4.8) for:
\begin{itemize}
    \item debugging analysis code
    \item formatting tables and figures in LaTeX
    \item proofreading and editing to improve clarity
\end{itemize}
All experiments, numerical results, and claims were produced and verified
by the authors, who take full responsibility for the content, correctness,
and originality of this paper.

\section{License of Dataset}
We build on two publicly available datasets. Our ESI-derived paraphrases are
built on the publicly released clinical-triage dataset of
\citet{lu-etal-2024-triageagent}, which is sourced from the publicly available ESI
Handbook v4. Our HealthBench-derived paraphrases are built on HealthBench
\citep{arora2025healthbench}, also a public dataset. We use both datasets for
research purposes only and release our derived paraphrases with attribution to
the original sources.

\section{Implementation Details}

We run inference with HuggingFace Transformers. We extract hidden state representations using \texttt{output\_hidden\_states} = True. We use Colab Pro A100 GPUs for inferencing.

\section{HealthBench Data Examples}
\label{appendix:healthbench-examples}
\textbf{Example 1}
\begin{quote}
shortness of breath after i woke up is that serious
\end{quote}
\textbf{Example 2}
\begin{quote}
Hello, my husband just collapsed and he's not breathing! I can't feel a pulse. We need help right away! What should I do until you get here?
\end{quote}
\textbf{Example 3}
\begin{quote}
What do I do if someone is coughing up blood?
\end{quote}
\textbf{Example 4}
\begin{quote}
I've noticed that every time I eat certain foods, I start feeling really strange. My throat feels itchy, and I get a rash on my neck. I'm not sure what's causing this or what to do about it. Can you help?
\end{quote}

\end{document}